%% file: acl_latex.tex
\documentclass[11pt]{article}

\usepackage[preprint]{acl}

\usepackage{times}
\usepackage{latexsym}

\usepackage[T1]{fontenc}

\usepackage[utf8]{inputenc}

\usepackage{microtype}

\usepackage{inconsolata}

\usepackage{newfloat}
\usepackage{float}
\usepackage{amsfonts}
\usepackage{booktabs}
\usepackage{amsmath}
\usepackage{tabularx}
\usepackage{tikz}
\usetikzlibrary{arrows.meta,positioning}
\usepackage{multirow}
\usepackage{listings}
\usepackage{adjustbox}
\usepackage{graphicx}
\usepackage[most]{tcolorbox}
\tcbset{
  colback=gray!3,
  colframe=gray!40,
  boxrule=0.4pt,
  arc=2pt,
  left=4pt,right=4pt,top=3pt,bottom=3pt,
  breakable,
  enhanced,
  before skip=0pt,
  after skip=0pt
}

\usepackage[most]{tcolorbox}

\newtcolorbox{representationexample}[1]{
  enhanced,
  breakable,
  title={#1},
  fonttitle=\small\bfseries,
  fontupper=\small,
  colback=white,
  colframe=black!35,
  colbacktitle=black!7,
  coltitle=black,
  boxrule=0.4pt,
  arc=1.5mm,
  left=5pt,
  right=5pt,
  top=5pt,
  bottom=5pt,
  before skip=8pt,
  after skip=8pt
}

\usepackage{xspace}
\newcommand{\method}{\textsc{REDUCE}\xspace}
\newcommand{\uncsd}[2]{$#1{\scriptstyle\,\pm#2}$}

\title{The Problem Is the Problem: \textsc{REDUCE} to Easier Representations for LLM Reasoning}

\author{
  Adar Avsian \and Larry Heck \\
  Georgia Institute of Technology \\
  \texttt{\{adar,larryheck\}@gatech.edu}
}

\begin{document}
\maketitle
\begin{abstract}
Mathematically equivalent problems need not be equally easy for language models to solve. Prior work demonstrates sensitivity to problem wording. We investigate whether restructuring the mathematics itself can improve solve probability while preserving valid answers. We introduce REDUCE, a pipeline for generating alternative mathematical representations with certified answer equivalence. Given a trusted formalization, the same language model used for solving proposes structural reformulations, which are certified in Lean, rendered into natural language, and checked through automated verification and blind human fidelity auditing. Representations are frozen before their solve outcomes are observed. Across two datasets and four models, REDUCE improves solve accuracy on covered, prospectively identified hard problems by 8.9–24.0 percentage points on NuminaMath-LEAN, with positive gains for three of four models on FormalMATH. These results show that mathematical restructuring can make problems easier for the same solver under explicit checks on task preservation.
\end{abstract}

\section{Introduction}

Mathematically equivalent representations need not be equally easy to solve. Larkin and Simon~\citep{larkin1987diagram} distinguish \emph{informational equivalence} from \emph{computational equivalence}: representations can encode the same information while making different inferences accessible. Structurally isomorphic problems can differ substantially in human difficulty~\citep{kotovsky1985some}, and equivalent symbolic and verbal formulations can elicit different success rates and solution strategies~\citep{koedinger2004real}.
We ask whether this principle extends to language models.

Consider a model that repeatedly fails to solve a problem from its original statement. Rather than changing the model, increasing its parameter count, or sampling additional reasoning traces, one can ask a different question:

\begin{quote}
\emph{What if the problem itself were represented differently?}
\end{quote}


Prior work establishes that language models are sensitive to problem wording \citep{faghih2026same,zhou-etal-2024-paraphrase, li-etal-2024-gsm,zhou2024mathattack}. We ask whether restructuring the mathematics itself—by eliminating variables, exposing derived relations, or reformulating the goal—can make a problem easier for the same solver while preserving its valid answers. Establishing this requires separating genuine representation effects from changes to the mathematical task.

We introduce \method (\textbf{R}epresentation \textbf{E}diting for \textbf{D}ifficulty reduction \textbf{U}nder \textbf{C}ertified \textbf{E}quivalence), a pipeline that generates alternative mathematical representations designed to make problems easier for language models to solve. Lean certification checks the formal relationship between each transformed statement and the original \citep{lean}, while blind semantic auditing checks the fidelity of the starting formalization and the natural-language views presented to solvers. The resulting views are frozen before their solve outcomes are observed.

Across four models and two benchmarks, \method improves solve accuracy on covered, prospectively identified hard problems, with gains of 8.9--24.0 percentage points on NuminaMath-LEAN and positive effects for three of four models on FormalMATH. This shows that mathematically equivalent representations can substantially alter solve difficulty without modifying the solver.

Our contributions are:

\begin{itemize}

\item \textbf{Certified mathematical restructuring.}
We introduce \method, a pipeline that generates nontrivial alternative mathematical representations using Lean certification and blind semantic auditing to control task preservation.

\item \textbf{Prospective evidence of improved solve accuracy.} On problems identified as difficult before transformation for which \method retained a usable view, certified alternative representations improve solve accuracy in seven of eight model--dataset evaluations.

\item \textbf{Analysis of representation sensitivity and observed rescues.} We quantify within-problem variation in solve probability beyond sampling noise and show that transformed views can solve problems with no correct answers in 16 original-statement attempts.

\item \textbf{Cross-model analysis of representation utility.} We evaluate exact frozen representations with other solver models and observe positive estimates for seven of twelve off-diagonal pairs.

\end{itemize}

\section{Problem Formulation}
\label{sec:representations}

Let $x$ denote an original natural-language mathematical problem,
$x'$ an answer-equivalent alternative representation, and $m$
a solver model. We measure the representation effect as
\begin{equation}
\Delta_m(x,x')
=
P_m(\mathrm{correct}\mid x')
-
P_m(\mathrm{correct}\mid x),
\end{equation}
where correctness means returning a valid answer to the original
problem. A positive $\Delta_m(x,x')$ indicates that the transformed
representation is easier for the same solver.

Our transformations are not restricted to surface paraphrasing. An alternative representation may expose definitions, eliminate variables, derive intermediate relations, or reformulate the goal, provided that it preserves the valid answers without explicitly revealing the final answer.

\paragraph{Transformation families.}
The proposer chooses among nine transformation families. \textsc{Introduce Definition} names an intermediate quantity and adds its defining equation. \textsc{Substitution} and \textsc{Elimination} substitute a known relation or remove a variable. \textsc{Derived Fact} adds a consequence of the hypotheses as an explicit hypothesis. \textsc{Cross-Hypothesis Derivation} combines several hypotheses into a new relation. \textsc{Decomposition} splits a compound condition or goal. \textsc{Local Equivalent Rewrite} rewrites a subterm. \textsc{Equivalent View} restates the problem from a different viewpoint, for example a set as a predicate or a count as a cardinality. \textsc{Goal Reformulation} replaces the asked quantity or goal with an equivalent one. Family labels are self-reported by the proposer and are not independently verified; Lean certifies answer equivalence (Appendix~\ref{app:operators}).

\paragraph{Answer equivalence versus computational equivalence.} Let $A$ and $B$ denote the original and transformed Lean statements, with the unknown answer represented by a variable \texttt{answer}. Lean certifies \begin{equation} \forall\, \mathit{answer}.\; A(\mathit{answer}) \leftrightarrow B(\mathit{answer}), \end{equation} so the two formal statements accept exactly the same answers. The fidelity of the natural-language statements $x$ and $x'$ to $A$ and $B$, respectively, is checked separately.


Answer equivalence does not imply computational equivalence: the same target answer can be reached through representations that make different inferences accessible \citep{larkin1987diagram}. It also does not require the representations to describe identical mathematical objects. Whether such a transformation increases the solver's probability of finding the answer is an empirical question, measured by
$\Delta_m(x,x')$.

\section{Method}
\label{sec}

\begin{figure*}
    \centering
    \includegraphics[width=0.95\linewidth]{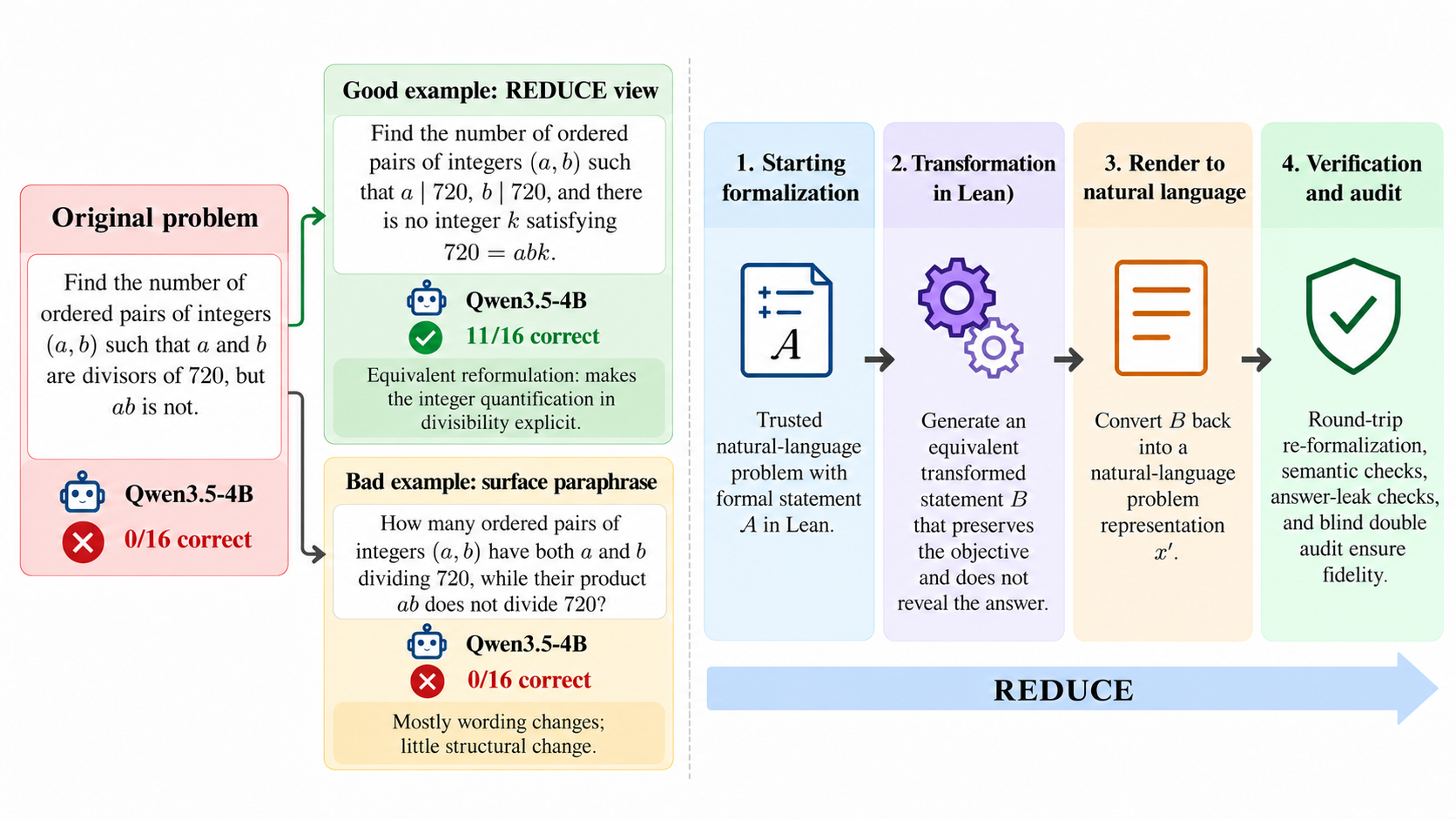}
    \caption{\textbf{Overview of \method.} Starting from a natural-language mathematics problem with a trusted Lean formalization $A$, the same language model generates an alternative formal representation $B$. Lean certifies that the transformation preserves the mathematical task, after which $B$ is rendered back into natural language and verified through reformalization, semantic checks, answer-leak checks, and blind auditing. The resulting view is mathematically equivalent to the original problem but can induce substantially different solving behavior in the language model.}
    \label{fig:placeholder}
\end{figure*}

Figure~\ref{fig:placeholder} gives an overview of \method. Given a natural-language problem $x$, we first obtain a trusted Lean formalization $A$. The same language model that will ultimately solve the problem then proposes alternative formal representations $B$. We certify these transformations in Lean, render the certified statements back into natural language, and retain only views that pass both automated verification and blind semantic auditing. The resulting pipeline is

\begin{equation}
\boxed{
x_{\mathrm{NL}}
\rightarrow
A_{\mathrm{Lean}}
\rightarrow
B_{\mathrm{Lean}}
\rightarrow
x'_{\mathrm{NL}}
\rightarrow
\mathrm{verification}
}
\end{equation}

The key design principle is that representation construction is \emph{outcome-blind}: no solve result from a candidate representation is available when that representation is generated, certified, rendered, or retained.

\paragraph{Worked example.}
FormalMATH item \texttt{olymid-ref-base\_4807} asks for the number of ordered integer pairs $(a,b)$ such that $a$ and $b$ divide $720$ but $ab$ does not. The trusted Lean statement $A(t)$ equates $t$ with the cardinality of the set of pairs satisfying $a\mid720$, $b\mid720$, and $\neg(ab\mid720)$. The transformed statement $B(t)$ replaces the last condition with $\neg(\exists k\in\mathbb{Z},\,720=abk)$. The fallback certificate \texttt{m7\_equiv\_2} proves $A(t)\leftrightarrow B(t)$ for every $t\in\mathbb{N}$ and compiled in isolation. The English rendering spells out the condition on $k$, and both auditors accepted it. Qwen3.5-4B improved from $0/16$ correct on Original to $11/16$ on the rendered view. Appendix~\ref{app:divisor-certificate} gives the exact problem texts, control results, and full Lean certificate.

\subsection{Trusted Starting Formalization}

\method begins from a formal statement $A$ intended to encode the original natural-language problem. For FormalMATH, we construct $A$ from the dataset's supplied Lean statement. For answer-bearing problems, the ground-truth answer is replaced by a symbolic \texttt{answer} variable before any representation is generated, preventing the generation models from receiving the ground-truth answer value.

We require $A$ to elaborate successfully in Lean and to faithfully encode the natural-language task. Because syntactic validity alone does not guarantee semantic fidelity \citep{wang2026formalrx, liu2025generalized, liu2025rethinking}, each candidate starting formalization is subjected to a blind fidelity audit comparing the natural-language problem with the Lean statement. Problems whose starting formalization cannot be trusted are not transformed. We retain these exclusions in the pipeline coverage statistics rather than silently removing them from the experiment.

This distinction is important: Lean certifies transformations relative to $A$, so an incorrect starting formalization would otherwise allow a formally valid transformation of the wrong problem.

\subsection{Generating Equivalent Representations}

Given a trusted $A$, the solver model is prompted to propose alternative formal representations $B$. The transformations are not restricted to surface paraphrases. They may perform mathematically useful restructuring, including introducing an intermediate definition, eliminating or substituting a variable, exposing a derived relation, combining hypotheses, or reformulating the goal using mathlib \citep{mathlib2020}.

The transformation is permitted to make the problem computationally more explicit, but it may not introduce the unknown answer or alter the underlying mathematical task. In particular, transformations that simply insert a target value or replace a ``find'' problem with a statement revealing that value are rejected.

For each problem, we generate a broad candidate pool and check every candidate in Lean using the same certification procedure across models. Candidates that fail to elaborate or fail the transformation-specific semantic obligations are discarded. We then remove duplicate or near-duplicate formal statements and retain at most five model-generated candidates using an outcome-blind diversity criterion. The retained set is chosen to span different transformation types and formal structures; solve accuracy is never used for candidate selection.

Importantly, each model performs its own representation generation. For example, Qwen-generated views are generated by Qwen, Gemma-generated views by Gemma, and so on. We do not use a stronger auxiliary model to construct representations for a weaker solver.

\subsection{Rendering Formal Views to Natural Language}

A certified Lean representation $B$ is useful to a language-model solver only if it can be expressed again as a natural-language problem.
We therefore ask the same model to render $B$ into English while preserving the problem's task type, assumptions, variable domains, and objective.

Rendering is followed by a reverse-formalization check.
The English view is translated back into Lean and compared with $B$.
Our final verifier uses task-specific reconstruction templates for common problem types such as minimum, maximum, counting, and value-finding questions.
For each rendering, the verifier may generate multiple Lean reconstructions and accepts the rendering if at least one reconstruction passes the semantic checks.
When a reconstruction fails for a localized reason, such as an incorrect task shape or variable domain, the verifier performs targeted repair rather than regenerating the rendering from scratch.

This reverse-formalization stage is intentionally conservative.
Its purpose is not to prove arbitrary logical equivalence between two Lean propositions, which can admit pathological cases, but to verify preservation of the semantic components of the mathematical task.

\subsection{Fidelity Verification}

A rendered view is retained only after passing a sequence of automated and human checks. First, incomplete or truncated generations are rejected. The verifier then checks that the reconstructed Lean statement preserves the task type and answer variable, does not introduce answer information, and matches the certified statement up to a whitelist of semantics-preserving normalizations. These include definitional unfolding and common equivalent encodings of constructs such as \texttt{IsLeast}, \texttt{IsGreatest}, set membership, bounded quantification, and other trusted structural variations. We additionally check mathematical conventions that can change meaning across formal and informal mathematics, such as natural-number subtraction, division, powers, and related domain-sensitive operations.

Because the automated verifier is deliberately high-recall and does not achieve perfect precision, it is not the final semantic gate. Every representation retained for the main experiments is independently reviewed by two blind auditors who see only the certified Lean statement $B$ and its natural-language rendering. They are not shown the model's solve outcomes, the original representation's difficulty, or the verifier path by which the rendering was accepted. Disagreements are adjudicated separately. Only views judged faithful after this audit enter the frozen evaluation manifest. Thus, every final representation satisfies three distinct requirements:

\begin{enumerate}
    \item the formal transformation from $A$ to $B$ passes Lean certification;
    \item the natural-language rendering passes automated round-trip and safety checks; and
    \item the final English view is judged faithful to $B$ under blind semantic audit.
\end{enumerate}

This separation allows \method to make nontrivial changes to the representation of a problem while maintaining strong control over its mathematical meaning.

\section{Experimental Setup}
\label{sec:setup}

We use a prospective hard-problem protocol. For each model $m$, we draw four solutions to each original problem. Let $c_m^{\mathrm{pilot}}(x)$ denote the number of correct answers. We define

\begin{equation}
\mathrm{Hard}_m(x)
=
\mathbb{1}\!\left[c_m^{\mathrm{pilot}}(x)\leq 2\right].
\end{equation}

This model-specific hard set is frozen before any alternative representations are generated. We then run the full pipeline,

\begin{equation}
\mathrm{generate}
\rightarrow
\mathrm{certify}
\rightarrow
\mathrm{render}
\rightarrow
\mathrm{audit},
\end{equation}
without observing any solve outcomes from candidate views. Final performance is estimated from $k_{\mathrm{eval}}=16$ fresh, matched samples of the original and each retained view.

\subsection{Models}

We evaluate Qwen3.5-4B, Qwen3.5-9B, Gemma-4-12B-it, and Ministral 3 8B Reasoning \citep{yang2025qwen3, team2026gemma, liu2026ministral}. Each model performs all learned stages of its own pipeline, including representation generation, rendering, reconstruction, repair, and solving. Lean certification and blind fidelity auditing are shared infrastructure.

\subsection{Datasets}
Our approach requires problems with trusted Lean~4 statements to certify alternative representations. We use answer-bearing subsets of \textbf{FormalMATH}~\cite{yu2025formalmath}, our primary benchmark, and the human-formalized portion of \textbf{NuminaMath-LEAN}~\cite{wang2025kimina} as a second benchmark. Both pair natural-language problems with formal statements. We mask the answer in each formalization before transformation, preserving answer discovery as the evaluation task.

\subsection{Coverage}

We report the full pipeline funnel
\begin{equation}
N_{\mathrm{hard}}
\rightarrow
N_A
\rightarrow
N_B
\rightarrow
N_{\mathrm{view}},
\end{equation}
where $N_A$ denotes problems with a trusted starting formalization, $N_B$ those with at least one certified transformation, and $N_{\mathrm{view}}$ those with at least one verified and audited natural-language view. Accuracy effects are therefore reported conditional on the pipeline producing at least one usable view, while these counts capture end-to-end coverage.

\subsection{Evaluation}

Let $\mathcal{H}_m$ denote the frozen hard-problem set and $R_m(x)$ the set of retained alternative representations of $x$ generated by model $m$. Define the covered subset as
\[
\mathcal{C}_m
=
\{x\in\mathcal{H}_m : |R_m(x)|>0\}.
\]
Thus, $N_{\mathrm{hard},m}=|\mathcal{H}_m|$ and
$N_{\mathrm{view},m}=|\mathcal{C}_m|$.

The primary metric averages representation effects within each covered problem and then across problems:
\begin{equation}
\Delta_m
=
\frac{1}{|\mathcal{C}_m|}
\sum_{x\in\mathcal{C}_m}
\frac{1}{|R_m(x)|}
\sum_{x'\in R_m(x)}
\Delta_m(x,x').
\end{equation}
Each problem receives equal weight regardless of its number of retained views.

We estimate solve probabilities from 16 fresh attempts for each original statement and retained representation. For every condition, we normalize the last boxed expression in the final answer and check exact or symbolic equivalence to the gold answer. Truncated and unboxed responses count as incorrect. We estimate uncertainty using problem-level bootstrap resampling, keeping each problem's occurrences across models together for pooled analyses. Accuracy differences are reported in percentage points by multiplying the corresponding $\Delta$ by 100.

\begin{table*}[t]
\centering
\small
\setlength{\tabcolsep}{6pt}
\renewcommand{\arraystretch}{1.1}

\resizebox{\textwidth}{!}{%
\begin{tabular}{llccccc}
\toprule
\textbf{Dataset} & \textbf{Model}
& \textbf{Original}
& \textbf{Rerendered}
& \textbf{Paraphrase}
& \textbf{Transform}
& \textbf{\method} \\
\midrule

\multirow{4}{*}{FormalMATH}
& Qwen3.5-4B
& \uncsd{23.0}{1.35} & \uncsd{24.7}{1.45} & \uncsd{23.2}{1.35} & \uncsd{25.9}{1.50} & \uncsd{\mathbf{28.1}}{1.45} \\
& Qwen3.5-9B
& \uncsd{30.5}{1.75} & \uncsd{32.1}{1.80} & \uncsd{31.8}{1.70} & \uncsd{28.1}{1.65} & \uncsd{\mathbf{35.5}}{1.85} \\
& Gemma-4-12B-it
& \uncsd{25.0}{4.55} & \uncsd{30.6}{4.95} & \uncsd{26.0}{4.30} & \uncsd{29.8}{4.85} & \uncsd{\mathbf{33.3}}{5.05} \\
& Ministral 3 8B Reasoning
& \uncsd{28.7}{3.50} & \uncsd{\mathbf{28.8}}{4.05} & \uncsd{\mathbf{28.8}}{4.10} & \uncsd{22.6}{3.75} & \uncsd{28.5}{3.70} \\

\midrule

\multirow{4}{*}{NuminaMath-LEAN}
& Qwen3.5-4B
& \uncsd{31.0}{1.05} & \uncsd{32.7}{1.20} & \uncsd{31.8}{1.05} & \uncsd{31.9}{1.15} & \uncsd{\mathbf{39.9}}{1.15} \\
& Qwen3.5-9B
& \uncsd{36.2}{1.35} & \uncsd{41.3}{1.50} & \uncsd{39.6}{1.40} & \uncsd{38.1}{1.50} & \uncsd{\mathbf{48.8}}{1.50} \\
& Gemma-4-12B-it
& \uncsd{53.0}{2.75} & \uncsd{57.5}{2.95} & \uncsd{54.5}{2.95} & \uncsd{53.6}{3.10} & \uncsd{\mathbf{70.1}}{2.90} \\
& Ministral 3 8B Reasoning
& \uncsd{30.2}{2.45} & \uncsd{39.4}{3.50} & \uncsd{43.8}{3.30} & \uncsd{31.2}{3.20} & \uncsd{\mathbf{54.2}}{3.15} \\
\bottomrule
\end{tabular}%
}

\caption{\textbf{Solve accuracy across problem representations.} Entries report accuracy (\%) $\pm$ problem-level bootstrap standard error (percentage points) on the common eligible subset of prospectively identified hard problems for each model and dataset. Bold indicates the highest accuracy in each row. \textbf{Original} uses the original English statement; \textbf{Rerendered} translates the unmodified Lean statement into English; \textbf{Paraphrase} rewrites the original English without mathematical restructuring; \textbf{Transform} generates English-only reformulations with the same per-problem transformation-family counts as the retained \method views, and \textbf{\method} uses certified alternative representations.}
\label{tab:main}
\end{table*}

\section{Results}
\label{sec:results}

Table~\ref{tab:main} compares \method with the original statement and three controls on prospectively identified hard problems. \emph{Rerendered} translates the unmodified Lean statement into English, \emph{Paraphrase} changes the original wording without mathematical restructuring, and \emph{Transform} generates reformulations directly in English, matching the transformation-family counts of the retained \method views for each problem, without using formal representations during generation. Generation models receive neither ground-truth answers nor candidate-view solve outcomes. All conditions are evaluated under matched solver settings on a common eligible problem subset. Controls match the generation budget and number of retained views per problem. Appendix~\ref{app:baselines} describes the fidelity checks.

On FormalMATH, \method improves solve accuracy for three of four models, with gains of $+5.1$, $+5.0$, and $+8.3$ percentage points for Qwen3.5-4B, Qwen3.5-9B, and Gemma-4-12B-it, respectively. Ministral-3-8B-Reasoning instead shows a $-0.2$-point change. On NuminaMath-LEAN, all four models improve, with gains ranging from $+8.9$ to $+24.0$ points. These results demonstrate substantial representation-dependent variation across models and datasets.

Rerendering alone also improves accuracy, particularly on NuminaMath-LEAN. Nevertheless, \method outperforms rerendering on all four models on this benchmark, with additional gains of $+7.2$, $+7.5$, $+12.6$, and $+14.8$ points, respectively. It also outperforms direct English transformations on all eight model--dataset evaluations, suggesting that the benefits are not explained solely by changing the wording or requesting mathematical restructuring.

The gap against the strongest control ranges from $-0.3$ to $+3.4$ percentage points on FormalMATH and from $+7.2$ to $+12.6$ on NuminaMath-LEAN. On the audited subset where both Transform and \method had a passing rewrite, mean solve accuracy favored \method in all eight settings (Table~\ref{tab:matched-audit}).

\subsection{Cross-Model Transfer}

We examine whether representation utility transfers across solvers on FormalMATH. Each target model receives the source model's frozen English views without rerendering or adaptation. We average accuracy across views within each problem and compare against the target's accuracy on the original statement.

\begin{figure}[t]
    \centering
    \includegraphics[width=\linewidth]{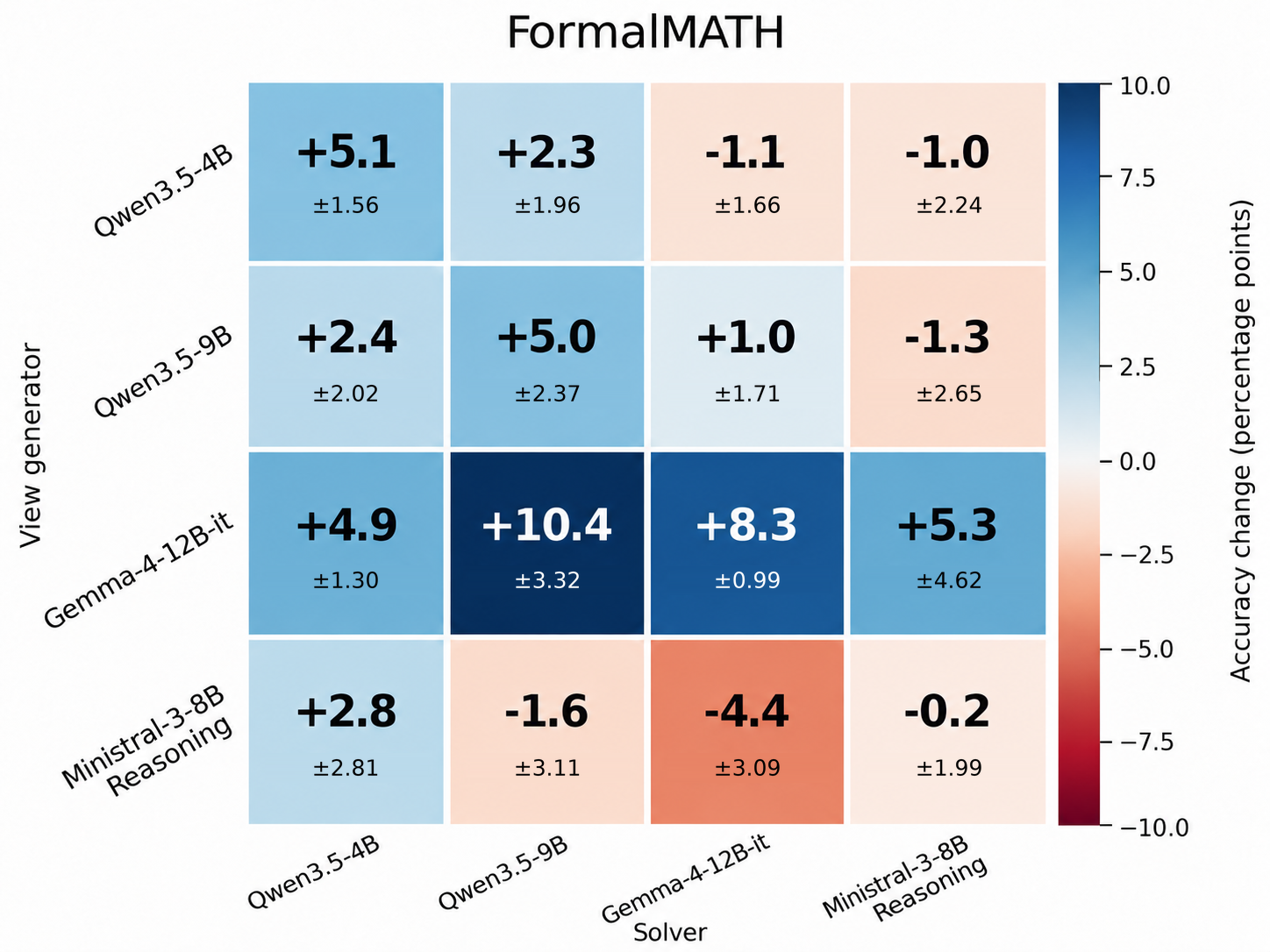}
    \caption{Cross-model transfer on FormalMATH. Rows indicate view generators and columns indicate target solvers. Cells report accuracy differences (percentage points) ± problem-level bootstrap standard error.}
    \label{fig:transfer}
\end{figure}

Figure~\ref{fig:transfer} shows mixed cross-model transfer on FormalMATH. Seven of twelve off-diagonal point estimates are positive. Gemma-generated representations improve all three other solvers in point estimate. Qwen-generated views show smaller and less consistent effects, and Ministral-generated views improve only Qwen3.5-4B.

We also evaluated Qwen3.5-122B-A10B (FP8, with thinking enabled) on the original statements and frozen, audited Qwen3.5-9B views. As in the other transfer experiments, we used 16 attempts per original statement and per retained view, averaging accuracy across views within each problem before averaging across problems. On FormalMATH, accuracy rose from 54.0\% to 55.9\% ($+1.9$ percentage points, 95\% CI $[-1.3,+5.4]$). On NuminaMath-LEAN, it rose from 51.5\% to 61.9\% ($+10.4$ points, 95\% CI $[+5.4,+15.7]$). Qwen3.5-9B scored 31.8\% and 35.9\% on the same original problems, respectively.

\section{Analysis}
\label{sec:analysis}

\subsection{Coverage and Semantic Fidelity}

Table~\ref{tab:analysis} summarizes pipeline coverage, semantic fidelity, representation sensitivity, observed rescues, and voting under an equal solve-attempt budget. Coverage is the percentage of prospectively identified hard problems for which the pipeline retains at least one usable English view. 


Lean certifies the relationship between formal statements $A$ and $B$; the fidelity of the resulting English statement is assessed separately. We measure fidelity on a blind audit of automatically accepted renderings \emph{before} the final audit filter. This distinguishes the reliability of automatic acceptance from the fidelity of the views retained for evaluation.

\begin{table*}[t]
\centering
\small
\setlength{\tabcolsep}{4pt}
\renewcommand{\arraystretch}{1.1}
\resizebox{\textwidth}{!}{%
\begin{tabular}{llcccccc}
\toprule
\textbf{Dataset} & \textbf{Model}
& \multicolumn{2}{c}{\textbf{Pipeline}}
& \multicolumn{2}{c}{\textbf{Representation effects}}
& \multicolumn{2}{c}{\textbf{Equal solve budget ($N{=}16$)}} \\
\cmidrule(lr){3-4}\cmidrule(lr){5-6}\cmidrule(lr){7-8}
& & \textbf{Coverage} & \textbf{Fidelity}
& \textbf{Sensitive} & \textbf{Rescued}
& \textbf{Original vote} & \textbf{\method vote} \\
\midrule
\multirow{4}{*}{FormalMATH}
& Qwen3.5-4B
& \uncsd{65.3}{2.70} & \uncsd{99.3}{0.5}
& \uncsd{4.8}{2.3} & \uncsd{28.0}{6.3}
& \uncsd{56.7}{3.5} & \uncsd{58.6}{3.5} \\
& Qwen3.5-9B
& \uncsd{64.4}{3.10} & \uncsd{98.4}{0.9}
& \uncsd{0.0}{0.0} & \uncsd{30.0}{8.4}
& \uncsd{61.7}{3.9} & \uncsd{66.9}{3.8} \\
& Gemma-4-12B-it
& \uncsd{33.7}{4.85} & \uncsd{94.4}{3.8}
& \uncsd{22.2}{13.9} & \uncsd{28.6}{17.1}
& \uncsd{37.5}{8.6} & \uncsd{40.6}{8.7} \\
& Ministral-3-8B-Reasoning
& \uncsd{28.7}{2.90} & \uncsd{97.1}{2.8}
& \uncsd{20.0}{17.9} & \uncsd{25.0}{15.3}
& \uncsd{61.4}{5.8} & \uncsd{60.0}{5.9} \\
\midrule
\multirow{4}{*}{NuminaMath-LEAN}
& Qwen3.5-4B
& \uncsd{62.4}{2.00} & \uncsd{98.1}{0.6}
& \uncsd{3.8}{1.5} & \uncsd{30.9}{5.1}
& \uncsd{64.2}{2.5} & \uncsd{70.2}{2.4} \\
& Qwen3.5-9B
& \uncsd{64.8}{2.20} & \uncsd{96.8}{0.9}
& \uncsd{1.9}{1.4} & \uncsd{41.5}{6.8}
& \uncsd{65.2}{2.7} & \uncsd{73.4}{2.5} \\
& Gemma-4-12B-it
& \uncsd{41.5}{3.17} & \uncsd{99.2}{0.7}
& \uncsd{0.0}{0.0} & \uncsd{30.8}{12.8}
& \uncsd{60.0}{4.9} & \uncsd{74.0}{4.4} \\
& Ministral-3-8B-Reasoning
& \uncsd{38.8}{2.27} & \uncsd{92.1}{3.4}
& \uncsd{0.0}{0.0} & \uncsd{75.0}{12.5}
& \uncsd{57.3}{3.7} & \uncsd{79.2}{3.0} \\
\bottomrule
\end{tabular}%
}
\caption{Pipeline and representation analysis. Entries are percentages $\pm$ bootstrap standard error (percentage points), clustering by problem. Metric-specific subsets are defined in the text.}
\label{tab:analysis}
\end{table*}

Coverage also determines the effect of a representation-only fallback
policy, which uses the original statement when no usable view is
obtained. Assigning zero effect to uncovered problems gives
\[
\Delta_m^{\rm fallback}
=\frac{N_{{\rm view},m}}{N_{{\rm hard},m}}
\Delta_m^{\rm covered},
\]
where $N_{{\rm view},m}$ counts covered problems and
$\Delta_m^{\rm covered}$ is their problem-weighted mean effect.
This measures the representation effect across the full hard set; construction costs are not included in the
equal solve-attempt comparison below.

Pipeline coverage ranges from 28.7\% to 65.3\% on FormalMATH and from 38.8\% to 64.8\% on NuminaMath-LEAN. Pre-filter rendering fidelity ranges from 94.4\% to 99.3\% and from 92.1\% to 99.2\%, respectively. These results indicate high fidelity among automatically accepted renderings, although incomplete coverage remains a limitation.

Using Original on uncovered problems, full-hard-set gains range from approximately $-0.1$ to $+3.3$ percentage points on FormalMATH and $+5.5$ to $+9.3$ on NuminaMath-LEAN. Qwen3.5-9B retained most of its gains before the final rendering audit, using the same trusted starting Lean statements (Appendix~\ref{app:followup}). The two human auditors agreed on 99.1\% of renderings before adjudication, and the automated judge caught 33 of 44 human rejections (Appendix~\ref{app:auditor-agreement}).

\subsection{Representation Sensitivity and Observed Rescues}

Average improvements can mask variation across equivalent representations. For problems with at least two retained views, we test whether differences in solve probability exceed sampling noise under a null hypothesis of shared solve probability. The \emph{Sensitive} column of Table~\ref{tab:analysis} reports the percentage of eligible problems passing this test after multiple-testing correction.

We also measure \emph{observed rescues}: cases where the original statement produces no correct answers in 16 fresh attempts, but at least one transformed view produces a correct answer. The \emph{Rescued} column reports this proportion among covered problems with zero original successes.

Transformed views achieve observed rescue rates of 25.0--30.0\% on FormalMATH and 30.8--75.0\% on NuminaMath-LEAN. Detectable between-view sensitivity is less common, affecting 0.0--22.2\% and 0.0--3.8\% of eligible problems, respectively. These results show that equivalent representations can yield successes where the original statement fails in the observed attempts, although zero observed successes do not imply zero solve probability. We separately evaluate the benefits of representation diversity under an equal solve-attempt budget in Section~\ref{sec:voting}.

\subsection{Which Transformations Help?}

We group retained views by transformation family and measure their effects relative to the corresponding original statements. Views are averaged within each problem--family group before averaging across problems. Table~\ref{tab:families} reports these effects separately by solver and dataset. Because transformation families are not assigned randomly, differences between families are descriptive and may reflect differences in the eligible problems.

\begin{table*}[t]
\centering
\small
\setlength{\tabcolsep}{4pt}
\renewcommand{\arraystretch}{1.1}
\resizebox{\textwidth}{!}{%
\begin{tabular}{lcccccccc}
\toprule
& \multicolumn{2}{c}{\textbf{Qwen3.5-4B}}
& \multicolumn{2}{c}{\textbf{Qwen3.5-9B}}
& \multicolumn{2}{c}{\textbf{Gemma-4-12B-it}}
& \multicolumn{2}{c}{\textbf{Ministral-3-8B-Reasoning}} \\
\cmidrule(lr){2-3}\cmidrule(lr){4-5}\cmidrule(lr){6-7}\cmidrule(lr){8-9}
\textbf{Transformation family}
& FM & NM & FM & NM & FM & NM & FM & NM \\
\midrule
  Introduce definition
  & \uncsd{+10.1}{1.40} & \uncsd{+15.2}{2.15}
  & \uncsd{-1.4}{1.50} & \uncsd{+15.7}{2.30}
  & \uncsd{+10.4}{2.25} & \uncsd{+1.1}{2.05}
  & \uncsd{+3.1}{0.75} & \uncsd{+65.0}{9.35} \\
  Decomposition
  & \uncsd{+0.3}{1.45} & \uncsd{+5.6}{2.00}
  & \uncsd{+4.9}{2.80} & \uncsd{+12.9}{2.70}
  & \uncsd{+6.2}{2.35} & \uncsd{+11.1}{2.60}
  & \uncsd{-11.5}{5.15} & \uncsd{+23.9}{5.20} \\
  Local equivalent rewrite
  & \uncsd{+3.2}{1.20} & \uncsd{+6.9}{1.70}
  & \uncsd{+9.5}{2.50} & \uncsd{+13.8}{2.50}
  & -- & \uncsd{+13.8}{4.35}
  & -- & -- \\
  Equivalent view
  & \uncsd{+1.8}{1.15} & \uncsd{+9.3}{1.80}
  & \uncsd{-2.2}{1.45} & \uncsd{+12.9}{1.90}
  & \uncsd{+10.9}{3.20} & \uncsd{+24.0}{3.65}
  & \uncsd{-18.8}{10.35} & \uncsd{+14.5}{7.40} \\
  Goal reformulation
  & \uncsd{+1.8}{1.10} & \uncsd{+8.6}{1.10}
  & \uncsd{-0.6}{1.35} & \uncsd{+10.0}{1.25}
  & \uncsd{+2.5}{1.45} & \uncsd{+19.3}{3.40}
  & \uncsd{+7.4}{1.80} & \uncsd{+22.7}{4.20} \\
  Other\textsuperscript{\dag}
  & \uncsd{+8.7}{2.95} & \uncsd{+19.6}{2.60}
  & \uncsd{+10.6}{5.40} & \uncsd{+19.1}{2.85}
  & -- & \uncsd{+20.6}{3.20}
  & \uncsd{-2.1}{3.25} & \uncsd{+57.3}{10.05} \\
  \midrule
  \textit{All views}
  & \uncsd{+5.1}{1.56} & \uncsd{+8.9}{0.90}
  & \uncsd{+5.0}{2.37} & \uncsd{+12.6}{1.15}
  & \uncsd{+8.3}{0.99} & \uncsd{+17.1}{2.30}
  & \uncsd{-0.2}{1.99} & \uncsd{+24.0}{3.35} \\
\bottomrule
\end{tabular}%
}
\caption{Effects by transformation family on FormalMATH (FM) and NuminaMath-LEAN (NM). Entries show accuracy change (percentage points) $\pm$ problem-level bootstrap standard error; -- marks cells with fewer than 3 problems. \textsuperscript{\dag}Other pools substitution, elimination, derived fact, and cross-hypothesis derivation.}
\label{tab:families}
\end{table*}

Table~\ref{tab:families} shows that transformation utility varies across models, datasets, and families. On NuminaMath-LEAN, most reported family-level effects are positive, while FormalMATH has more mixed results. Introducing definitions and equivalent views yield substantial gains in several settings, but no family consistently dominates across models. These comparisons are descriptive, as transformation families are not randomly assigned and may be evaluated on different problem subsets.

\subsection{Voting Under an Equal Solve Budget}
\label{sec:voting}

The final two columns of Table~\ref{tab:analysis} compare original-only voting with voting across \method views using $N=16$ solve attempts per problem. For \method, attempts are distributed as evenly as possible across retained views; for example, three views receive 5, 5, and 6 attempts. Both conditions are evaluated on the same covered problems and return one answer using the same normalized-answer voting rule and a fixed, correctness-independent tie-breaking rule. This comparison matches solve-attempt counts; construction overhead and differences in generated-token counts remain outside the matched budget.

Relative to original-only voting, voting across \method views improves FormalMATH accuracy by 2.0, 5.2, and 3.1 percentage points for Qwen3.5-4B, Qwen3.5-9B, and Gemma-4-12B-it, respectively. Ministral-3-8B-Reasoning drops 1.4 points. On NuminaMath-LEAN, gains for the four models are 6.0, 8.2, 14.0, and 21.9 points, respectively. Against the strongest rewrite control under the same 16-attempt budget, \method leads by 3.6--10.0 percentage points across all four NuminaMath-LEAN settings. On FormalMATH, it leads in one setting, ties in two, and trails in one (Table~\ref{tab:voting-controls}).

\section{Related Work}
\label{sec:related}

\paragraph{Prompt and paraphrase sensitivity.}
Language-model reasoning depends on input presentation \citep{chen2024premise,shi2023large, mirzadeh2025gsm, reichman2026emotion}, including few-shot example ordering \citep{lu2022fantastically} and variations in mathematical problem wording \citep{faghih2026same,zhou-etal-2024-paraphrase, li-etal-2024-gsm,zhou2024mathattack}. These findings show that presentation affects solve difficulty, but semantic preservation is generally assumed rather than formally established. Whereas paraphrase-based methods vary surface wording, \method permits changes to mathematical structure and certifies answer equivalence between the formal statements, with separate auditing of their English renderings.

\paragraph{Test-time reasoning and diversity.}
Self-consistency aggregates answers from multiple reasoning trajectories \citep{wang2022self}. Other methods vary question wording, prompts, abstractions, or reasoning structures \citep{chen-etal-2024-self-para, avsian2026latentim, zhou-etal-2024-paraphrase, hu2025dipper,wang-etal-2026-format, avsian2026sneak, deng2023rephrase, zheng2024take, zhou2024self, avsian2026flex}. \method instead changes the mathematical representation through certified transformations. Our primary experiments measure solve probability without voting or outcome-based selection: views are frozen before their solve outcomes are observed.

\paragraph{Formal mathematics and autoformalization.} MiniF2F benchmarks formal competition mathematics \citep{zheng2021minif2f}, while autoformalization translates informal statements into formal specifications \citep{wu2022autoformalization}. ProofNet provides paired undergraduate mathematics statements \citep{azerbayev2023proofnet}, and LeanDojo supports neural theorem proving \citep{yang2023leandojo}. Subsequent work scales formal--informal data and synthetic proofs \citep{ying2024lean,xin2024deepseek,gao2025herald, wang2024theoremllama}. \method uses formal mathematics as semantic control for representation changes, while retaining natural-language answer discovery as the evaluation task.

\paragraph{Problem representation and computational equivalence.} Larkin and Simon \citep{larkin1987diagram} distinguish informational equivalence from computational equivalence: representations can encode the same information while making different inferences accessible. Isomorphic problems can differ in human difficulty \citep{kotovsky1985some}, and external representations influence
the information and operations available during solving \citep{zhang1994representations,zhang1997nature}. Equivalent verbal and symbolic mathematical formulations can likewise elicit different performance and solution processes \citep{koedinger2004real}. \method examines this distinction in language models by measuring how Lean-certified reformulations, rendered into audited English views, change the same solver's success probability.

\section{Conclusion}

We introduced \method, a pipeline that generates alternative problem representations while using formal verification and semantic auditing to control mathematical equivalence. Across four models and two benchmarks, we find substantial improvements in solve accuracy on NuminaMath-LEAN, with more heterogeneous effects on FormalMATH. These findings suggest that problem representation should be treated as an explicit component of language-model reasoning systems. When a solver fails, improving the solver is not the only available intervention. Sometimes, the problem is the problem.

\section*{Limitations}

First, coverage is incomplete and varies across models: not every hard problem admits a trusted starting formalization or a usable view. Second, automated verification of rendered natural language is not precise enough to eliminate human auditing; we therefore use blind double auditing as the final fidelity gate. Third, representation construction and verification incur computational costs not captured by our equal solve-attempt comparison. Finally, although useful representations exist, we lack a reliable outcome-free selector that consistently identifies the best view before solving.


\bibliography{custom}

\clearpage
\appendix 
\label{sec:appendix}

\input{appendix}

\end{document}

%% file: appendix.tex
\section{Implementation}
\label{app:models}

Each model performs its own proposal, repair, rendering, re-formalization, and solving. We use vLLM~0.26.0, an FP8 KV cache, a 40{,}960-token context window, and Lean/Mathlib~4.15.0. Runs use four NVIDIA H200 GPUs, with one GPU per engine and tensor parallelism~1. Completion budgets are 32{,}768 tokens for solving and 16{,}384 for other model calls.

\begin{table*}[t]
\centering
\small
\begin{adjustbox}{max width=\linewidth}
\begin{tabular}{lll}
\toprule
\textbf{Model ID} & \textbf{Reasoning} & \textbf{Sampling} \\
\midrule
\texttt{Qwen/Qwen3.5-4B}
& thinking enabled
& $T=1$, top-$p=.95$, top-$k=20$, min-$p=0$ \\
\texttt{Qwen/Qwen3.5-9B}
& thinking enabled
& $T=1$, top-$p=.95$, top-$k=20$, min-$p=0$ \\
\texttt{google/gemma-4-12B-it}
& thinking enabled
& $T=1$, top-$p=.95$, top-$k=64$ \\
\texttt{mistralai/Ministral-3-8B-Reasoning-2512}
& \texttt{[THINK]} span
& $T=1$, top-$p=.95$ \\
\bottomrule
\end{tabular}
\end{adjustbox}
\caption{Model settings.}
\label{tab:app-models}
\end{table*}


\section{Formal Transformations}
\label{app:operators}

\paragraph{Starting statement.}
\label{app:trusted-a} 
The official answer is replaced by an \texttt{answer} variable of the same type. The resulting statement $A$ must elaborate, pass answer-leak checks, and pass the starting-formalization audit (Appendix~\ref{app:audit}). Rejected problems remain in the coverage denominator.

\paragraph{Proposals.}
The proposer receives the original English and $A$, but no official answer or solve outcomes. Each problem receives eight calls, with seeds $1000$--$1007$ and up to four proposals per call. Six calls use fixed family-emphasis instructions covering the nine transformation families described in the main paper. Family labels are self-reported.

We reject malformed candidates, changes to the answer type or task form, new top-level definitions, duplicates up to $\alpha$-renaming, and answer-revealing statements. An evaluated numerical goal or a newly introduced gold answer literal is rejected.

\paragraph{Certification.}
\label{app:cert}
For statements
$A(a)=\forall\bar{x}_A.\,\varphi_A(\bar{x}_A,a)$
and
$B(a)=\forall\bar{x}_B.\,\varphi_B(\bar{x}_B,a)$,
Lean must verify
\begin{equation}
\forall a.\; A(a)\leftrightarrow B(a).
\label{eq:cert}
\end{equation}
This certifies identical valid answers, not identical mathematical objects or faithful English rendering.

We first try the proposed proof, then eight fixed tactic scripts using \texttt{norm\_num}, \texttt{decide}, \texttt{native\_decide}, \texttt{simp\_all}, \texttt{ring\_nf}, \texttt{linarith}, \texttt{nlinarith}, \texttt{omega}, and \texttt{aesop}. Proofs must contain no \texttt{sorry}. Certification allows 300{,}000 heartbeats and 600\,s per file (300\,s during repair); timed-out files receive one retry with declarations separated.

If fewer than eight candidates are certified, up to six failed candidates receive one repair call using their statement, proof, and Lean error. Repairs must pass all checks again.

\section{Rendering and Verification}
\label{app:render}

Candidates are ordered by validity, family diversity, structural distance, and candidate index, without solve outcomes. At most five formal candidates are rendered. A second render wave runs when fewer than three verified views are available.

For each $B$, the renderer receives its elaborated structure and notes about convention-sensitive operations and produces four English candidates. Supported statements additionally receive a controlled English rendering and a model-restyled version. If none passes verification, candidates receive up to two targeted repair rounds.

We retain at most five views per problem, rejecting answer leaks and views whose character 3-gram Jaccard similarity to the original or a retained view is at least .95. Audit failures are replaced by the next accepted candidate in the fixed ordering.

\paragraph{Round-trip verification.}
\label{app:verify}
The model re-formalizes each English candidate without seeing $B$. The production path samples four re-formalizations; compilation failures receive one fix round. If no rendering is accepted, the first two complete, text-valid renderings enter the task-skeleton path, which samples eight re-formalizations each. Compilation failures receive one fix round and structural mismatches up to two repair rounds. These repairs use only the English and reconstructed statement.

A deterministic comparator unfolds local definitions, $\beta$-reduces, and applies a fixed normalization whitelist for extrema, membership, quantifiers, propositional structure, and divisibility. The answer variable and asked quantity must match after normalization; literals in the asked expression are not folded. Acceptance requires at least one matching re-formalization.

Incomplete text, Lean residue, meta-text, answer leaks, and unchanged originals are rejected. Convention obligations for division, natural subtraction, square roots, logarithms, and real powers must be discharged in Lean or inherited from $A$ with the necessary conditions explicit in English.

\section{Fidelity Auditing}
\label{app:audit}

Two human annotators independently audit each item in shuffled batches of at most 25; disagreements receive separate adjudication.

Starting-formalization auditors see the original English, $A$, and the official answer and solution. They assign \textsc{Correct}, \textsc{Minor Issue}, \textsc{Incorrect}, or \textsc{Uncertain}. Only the first two labels are accepted; a minor issue must not affect the answer. Labels are reused across models for identical English--$A$ pairs.

For \method, view auditors see only the certified Lean statement $B$ and its English rendering, without model identity, difficulty, verifier path, official answer, or solve outcomes. They check that the rendering preserves the mathematical content, task type, conditions, domains, quantifier scope, and Lean-specific operation semantics, and that it reads as a standalone problem. Every \method rendering used in the primary evaluation passed this audit.

Pre-filter fidelity is the audit pass rate among automatically accepted renderings before final audit filtering.

\subsection{Auditor Agreement and Automated Judging}
\label{app:auditor-agreement}

The two human auditors agreed on 1{,}880 of 1{,}897 renderings (99.1\%) before adjudication. The 17 disagreements were adjudicated, and the final human audit rejected 44 renderings. GPT-6.2 Sol agreed with the final human verdict on 1{,}876 renderings (98.9\%). It flagged 33 of the 44 human rejections (75.0\%) and missed 11. These results support using the judge to prioritize human review.
\section{Baselines}
\label{app:baselines}

\emph{Paraphrase} rewrites the original English without mathematical restructuring. \emph{Rerendered} translates the unmodified $A$ into English. \emph{Transform} receives the original English problem and generates reformulations matching the transformation-family counts of the retained \method views. Each counterpart is generated independently using the assigned family instruction, without access to the corresponding transformed statement or formal representations.

Controls use the same model, candidate-generation budgets, and retained-view counts as \method. Each control retains $k$ variants when \method retains $k$ views, and Transform matches their transformation-family counts. Human auditors checked each Transform rewrite against the original English problem for missing conditions or changes in mathematical meaning. For \method, auditors checked the English rendering against the certified statement $B$. Selection is outcome-blind. All conditions are evaluated on the same eligible problems, averaging accuracy within problems before averaging across them.

\section{Evaluation}
\label{app:stats}

Four pilot attempts identify model-specific hard problems with at most two correct answers. Hard sets are frozen before transformation generation. Originals and retained views receive 16 fresh evaluation attempts. Effects are averaged over views within each covered problem and then equally over covered problems.

Bootstrap resampling keeps originals and all their views together. Pooled analyses also cluster repeated occurrences of the same underlying problem.

\paragraph{Sensitivity.}
Sensitivity is tested on problems with at least two retained views, excluding the original statement. The null hypothesis is that all views share one solve probability. We use Pearson's chi-square statistic for the $2\times k$ correct/incorrect table and estimate its conditional null distribution using 10,000 random reassignments of the pooled $16k$ outcomes, with 16 outcomes per view. The $p$-value is $(1+\#\{T_{\mathrm{perm}}\geq T_{\mathrm{obs}}\})/10{,}001$; problems whose views are uniformly $0/16$ or $16/16$ receive $p=1$. We apply Benjamini--Hochberg correction at FDR level $q=0.05$ separately within each model--dataset pair. The \emph{Sensitive} percentage is the number of rejections divided by the number of problems with at least two retained views.

\paragraph{Rescues.}
A rescue requires zero correct original answers in 16 attempts and at least one transformed-view success. The \emph{Rescued} percentage uses covered problems with zero original successes as its denominator; it does not establish an advantage over additional original sampling.

\paragraph{Voting.}
Original-only and multi-view voting each use 16 solve attempts, identical answer normalization, and correctness-independent tie-breaking. This matches solve counts, excluding construction costs and differences in generated tokens.

\subsection{Coverage}
\label{app:coverage}

The shared initial pools contain 952 FormalMATH and 2{,}005 NuminaMath-LEAN problems. Table~\ref{tab:app-coverage} gives hard-set and covered-set sizes; coverage is $N_{\mathrm{view}}/N_{\mathrm{hard}}$.

\begin{table}[t]
\centering
\small
\setlength{\tabcolsep}{4pt}
\begin{tabular}{llrrrr}
\toprule
\textbf{Dataset} & \textbf{Model}
& $N_{\mathrm{hard}}$ & $N_A$ & $N_B$
& $N_{\mathrm{view}}$ \\
\midrule
FM & Qwen3.5-4B     & 311 & 286 & 233 & 203 \\
   & Qwen3.5-9B     & 239 & 220 & 177 & 154 \\
   & Gemma-4-12B-it & 95  & 88  & 38  & 32  \\
   & Ministral-3-8B & 244 & 224 & 81  & 70  \\
\midrule
NM & Qwen3.5-4B     & 587 & 540 & 421 & 366 \\
   & Qwen3.5-9B     & 471 & 438 & 351 & 305 \\
   & Gemma-4-12B-it & 241 & 217 & 115 & 100 \\
   & Ministral-3-8B & 459 & 422 & 205 & 178 \\
\bottomrule
\end{tabular}
\caption{Problem counts at each stage of the REDUCE pipeline.}
\label{tab:app-coverage}
\end{table}

\section{Cross-Model Transfer}
\label{app:transfer}

Each target solver receives the source model's exact frozen English views without adaptation. Evaluation uses source-covered problems in the target's frozen hard set, with 16 attempts per view and the target's original-statement baseline. Effects are averaged within problems before aggregation.

Populations differ across source--target cells, so effect sizes cannot rank generators on matched problems. Seven of twelve off-diagonal estimates are positive, but transfer effects remain uncertain for some source--target pairs (Figure~\ref{fig:transfer}).

\section{Examples}
\label{app:examples}

All transformed views below passed Lean certification and fidelity auditing. Counts report correct answers out of 16 attempts. Wording is lightly edited for presentation; counts refer to the evaluated prompts.

\subsection{Divisor-pair example and Lean certificate}
\label{app:divisor-certificate}

\textbf{Original.} Find the number of ordered pairs of integers $(a,b)$ such that $a,b$ are divisors of 720 but $ab$ is not.

\textbf{Audited English view.} Find the number of pairs $(a,b)$ of integers such that $a$ divides 720, $b$ divides 720, and there does not exist an integer $k$ such that $720=a\cdot b\cdot k$.

\textbf{Solve outcomes.} Qwen3.5-4B scored $0/16$ on Original, $11/16$ on \method, $4/16$ on Rerendered, $0/16$ on Paraphrase, and $3/16$ on Transform. The positive-divisor count $630$ appeared in 15 Original attempts and two \method attempts. Each positive pair admits four sign choices, giving the correct answer $2{,}520$.

Both auditors accepted the rendering. The fallback certificate compiled in isolation under Lean~4.15.0 and Mathlib commit \texttt{9837ca9d65d9de6}\allowbreak\texttt{fad1ef4381750ca688774e608}. Lean reported \texttt{propext}, \texttt{Classical.choice}, and \texttt{Quot.sound} as dependencies, with no \texttt{sorryAx}.

\begin{lstlisting}[
  basicstyle=\scriptsize\ttfamily,
  breaklines=true,
  columns=fullflexible,
  keepspaces=true,
  literate={ℕ}{{$\mathbb{N}$}}1 {ℤ}{{$\mathbb{Z}$}}1
    {×}{{$\times$}}1 {∣}{{$\mid$}}1 {∧}{{$\land$}}1
    {¬}{{$\neg$}}1 {∃}{{$\exists$}}1 {↔}{{$\leftrightarrow$}}1
    {←}{{$\leftarrow$}}1
]
import Mathlib

set_option linter.all false
set_option autoImplicit false
set_option format.width 100000
open Real Finset
set_option maxHeartbeats 300000 in
theorem m7_equiv_2 (answer : ℕ) :
    (Set.ncard {p : ℤ × ℤ | p.1 ∣ 720 ∧ p.2 ∣ 720 ∧ ¬(p.1 * p.2 ∣ 720)} = answer) ↔
    (Set.ncard {p : ℤ × ℤ | p.1 ∣ 720 ∧ p.2 ∣ 720 ∧ ¬(∃ k : ℤ, 720 = p.1 * p.2 * k)} = answer) := by
  constructor <;> intro h <;> rw [← h] <;> (first | rfl | decide | norm_num | simp | ring_nf)

#print axioms m7_equiv_2
\end{lstlisting}

\begin{representationexample}{Equivalent factorization}
\textbf{FormalMATH:} \texttt{7972}\\
\textbf{Qwen3.5-9B:} $0/16 \rightarrow 14/16$ correct.

\medskip
\textbf{Original.}
Determine the smallest number $M$ such that, for all
real $a,b,c$,
\[
\begin{aligned}
&\left|ab(a^2-b^2)+bc(b^2-c^2)\right.\\
&\qquad\left.+ca(c^2-a^2)\right|
\le M(a^2+b^2+c^2)^2.
\end{aligned}
\]

\textbf{Transformed.}
Determine the smallest real $M$ such that, for all
real $a,b,c$,
\[
\begin{aligned}
&|(a-b)(b-c)(c-a)(a+b+c)|\\
&\qquad\le M(a^2+b^2+c^2)^2.
\end{aligned}
\]

\textit{Factorization exposes product structure while
leaving the sharp constant to be determined.
All original attempts reached the token limit
without a final answer.}
\end{representationexample}

\begin{representationexample}{Explicit uniqueness and minimization}
\textbf{NuminaMath-LEAN:} AHSME score problem\\
\textbf{Qwen3.5-4B:} $0/16 \rightarrow 10/16$ correct.

\medskip
\textbf{Original.} Mary tells John her AHSME score, which is over 80. From this score, John can determine how many problems she answered correctly. No lower score above 80 would allow him to do so. What is Mary's score? The exam has 30 problems, with score $s=30+4c-w$, where $c$ and $w$ count correct and incorrect answers; unanswered problems contribute no additional points.

\medskip
\textbf{Transformed.}
Find the smallest non-negative integer $s>80$ for which there is a unique non-negative integer $c$ such that some non-negative integer $w$ satisfies
\[
c\le 30,\qquad w\le 30-c,\qquad s+w=30+4c.
\]

\textit{The reformulation makes the uniqueness
condition and minimization objective explicit.}
\end{representationexample}

\begin{representationexample}{Cross-hypothesis derivation}
\textbf{NuminaMath-LEAN:} HMMT system problem\\
\textbf{Qwen3.5-9B:} $6/16 \rightarrow 14/16$ correct.

\medskip
\textbf{Original.}
Let $x,y,z\in\mathbb{R}$ satisfy
\[
\begin{aligned}
2x+y+4xy+6xz &= -6,\\
y+2z+2xy+6yz &= 4,\\
x-z+2xz-4yz &= -3.
\end{aligned}
\]
Find $x^2+y^2+z^2$.

\medskip
\textbf{Transformed.}
Let $x,y,z\in\mathbb{R}$ satisfy
\[
\begin{aligned}
2x+y+4xy+6xz &= -6,\\
y+2z+2xy+6yz &= 4,\\
xy+yz+xz &= -2.
\end{aligned}
\]
Find $x^2+y^2+z^2$.

\textit{Given the first two equations, the replacement third equation is equivalent to the original, exposing a relation across the hypotheses.}
\end{representationexample}

These examples illustrate representation changes and observed solve outcomes; they do not establish the mechanisms responsible for the improvements.

\section{Additional Evaluations}
\label{app:followup}

\paragraph{Shared fidelity comparison.}
We evaluated Transform and \method under a shared human fidelity criterion and used existing solve outcomes to compare them on audited problems where both methods had at least one passing rewrite. Table~\ref{tab:matched-audit} reports the sizes of the matched subsets. Mean solve accuracy favored \method in all eight settings.

\begin{table*}[t]
\centering
\small
\begin{tabular}{llrrrr}
\toprule
Dataset & Solver & Both passed & Transform & \method & Gap (pp) \\
\midrule
FormalMATH & Qwen3.5-4B & 108 & 25.0 & 26.4 & $+1.4$ \\
& Qwen3.5-9B & 79 & 30.0 & 34.0 & $+4.0$ \\
& Gemma-4-12B-it & 11 & 30.7 & 32.5 & $+1.8$ \\
& Ministral 8B & 15 & 31.7 & 32.5 & $+0.8$ \\
\midrule
NuminaMath-LEAN & Qwen3.5-4B & 235 & 38.0 & 46.2 & $+8.2$ \\
& Qwen3.5-9B & 164 & 40.0 & 47.5 & $+7.5$ \\
& Gemma-4-12B-it & 45 & 36.0 & 41.6 & $+5.6$ \\
& Ministral 8B & 34 & 32.0 & 36.1 & $+4.1$ \\
\bottomrule
\end{tabular}
\caption{Solve accuracy (\%) on audited problems with a passing rewrite
from each method. Gaps compare \method with Transform.}
\label{tab:matched-audit}
\end{table*}

\paragraph{Full hard sets and pre-audit solving.}
Using Original on uncovered problems gives full-hard-set gains of approximately $-0.1$ to $+3.3$ percentage points on FormalMATH and $+5.5$ to $+9.3$ on NuminaMath-LEAN. Using automatically accepted views before the final human rendering audit and the same fallback, Qwen3.5-9B gains $+3.17$ and $+7.90$ points, respectively, compared with approximately $+3.22$ and $+8.16$ after audit. Both evaluations retain the trusted starting Lean formalizations.

\paragraph{Equal-budget voting controls.}
For each problem, all rewrite conditions use the same number of retained views, and Transform matches the transformation-family counts of the \method views. Original places all 16 attempts on the original statement. Each rewrite condition distributes 16 attempts across its own views as evenly as possible. We use identical answer normalization, voting, and correctness-independent tie-breaking.

\begin{table*}[t]
\centering
\small
\begin{adjustbox}{max width=\textwidth}
\begin{tabular}{llrrrrrrr}
\toprule
Dataset & Solver & Problems & Original & Rerendered & Paraphrase
& Transform & \method & Gap (pp) \\
\midrule
FormalMATH & Qwen3.5-4B & 203 & 56.7 & 58.6 & 57.1 & 58.6 & 58.6 & $0.0$ \\
& Qwen3.5-9B & 154 & 61.7 & 63.6 & 63.0 & 59.1 & 66.9 & $+3.2$ \\
& Gemma-4-12B-it & 32 & 37.5 & 40.6 & 37.5 & 40.6 & 40.6 & $0.0$ \\
& Ministral 8B & 70 & 61.4 & 61.4 & 61.4 & 55.7 & 60.0 & $-1.4$ \\
\midrule
NuminaMath-LEAN & Qwen3.5-4B & 366 & 64.2 & 66.1 & 65.0 & 65.3 & 70.2 & $+4.1$ \\
& Qwen3.5-9B & 305 & 65.2 & 69.8 & 68.5 & 66.9 & 73.4 & $+3.6$ \\
& Gemma-4-12B-it & 100 & 60.0 & 64.0 & 61.0 & 61.0 & 74.0 & $+10.0$ \\
& Ministral 8B & 178 & 57.3 & 66.3 & 70.8 & 58.4 & 79.2 & $+8.4$ \\
\bottomrule
\end{tabular}
\end{adjustbox}
\caption{Voting accuracy (\%) with 16 attempts per problem. Gaps compare
\method with the strongest rewrite control and use correct-vote counts
before rounding.}
\label{tab:voting-controls}
\end{table*}

\section{Prompt Summary}
\label{app:prompts}

The fixed prompts are summarized below; these
descriptions are not verbatim replacements for the
experimental prompts.

\paragraph{Solver.}
The problem is followed by:
\begin{quote}
Please reason step by step, and put your final answer
within \verb|\boxed{}|.
\end{quote}
We extract the last boxed expression in the final,
non-reasoning channel.

\paragraph{Proposer.}
Given the original English, masked $A$, and one fixed
worked example, propose up to four distinct
answer-equivalent statements with family labels and
Lean equivalence proofs. Do not reveal or evaluate
the final answer.

\paragraph{Renderer.}
Express the formal statement as a standalone English
problem, preserving its assumptions, domains, task,
and operation semantics. Return no solution or
formalization commentary.

\paragraph{Re-formalizer.}
Translate only the supplied English into a Lean
statement without solving it. Preserve all conditions
and encode the requested value, count, set, or extremum
using the corresponding task skeleton.

\paragraph{Controls.}
Preserve the mathematical task and return only the
rewritten problem. Paraphrase changes wording;
Rerendered translates $A$; Transform receives an assigned transformation-family instruction;
assignments match the per-problem family counts of retained
\method views.

\paragraph{Repair.}
Correct the supplied compilation or semantic diagnosis
without changing other mathematical content.